\documentclass[letterpaper,10pt,conference]{ieeeconf}
\IEEEoverridecommandlockouts
\usepackage[T1]{fontenc}
\usepackage{times}
\usepackage{amsmath,amssymb}
\usepackage{algorithm}
\usepackage{algpseudocode}
\usepackage{booktabs}
\usepackage{graphicx}
\usepackage{url}
\usepackage{xspace}
\usepackage{xcolor}
\usepackage[font=small]{caption}
\usepackage[hidelinks]{hyperref}
\def\secref#1{Sec.~\ref{#1}}
\def\figref#1{Fig.~\ref{#1}}
\def\tabref#1{Table~\ref{#1}}
\def\eqref#1{Eq.~(\ref{#1})}
\def\algref#1{Alg.~\ref{#1}}
\definecolor{sdgray}{gray}{0.5}
\newcommand{\sd}[1]{{\scriptsize\textcolor{sdgray}{$\pm$#1}}}
\newcommand{\msd}[2]{#1\sd{#2}}
\newcommand{\bmsd}[2]{\textbf{#1}\sd{#2}}
\newcommand{\method}{AgentHOI\xspace}
\newcommand{\R}{\mathbb{R}}
\newcommand{\E}{\mathbb{E}}

\title{\LARGE \bf AgentHOI: A Promptable Agentic Framework for\\
Robust Humanoid-Object Interaction}
\author{%
  \authorblockN{%
    \textbf{Yufei Liu}\textsuperscript{1,2}\quad
    \textbf{Xieyuanli Chen}\textsuperscript{1}\quad
    \textbf{Zilong Zhang}\textsuperscript{2}\quad
    \textbf{Ang Li}\textsuperscript{2}\quad
    \textbf{Hainan Pan}\textsuperscript{1}\\
    \textbf{Kaihong Huang}\textsuperscript{1}\quad
    \textbf{Zhiwen Zeng}\textsuperscript{1}\quad
    \textbf{Yan Xie}\textsuperscript{2}\quad
    \textbf{Huimin Lu}\textsuperscript{1}%
    \thanks{\textsuperscript{1}College of Intelligence Science and Technology,
      the National Key Laboratory of Equipment State Sensing and Smart Support,
      and the School of Future Technology, National University of Defense Technology, China.
      \textsuperscript{2}Honor Robotics Team. Corresponding authors: Yan Xie and Huimin Lu.
      Project leader: Zilong Zhang.}}}
\makeatletter
\renewcommand{\@IEEEauthorblockconfadjspace}{-0.55em}
\newcommand{\hardwareteasercaption}[1]{\def\@captype{figure}\caption{#1}}
\makeatother
\IEEEaftertitletext{%
 \vspace{-10pt}%
 \begin{minipage}{\textwidth}%
 \centering
 \includegraphics[width=0.95\textwidth]{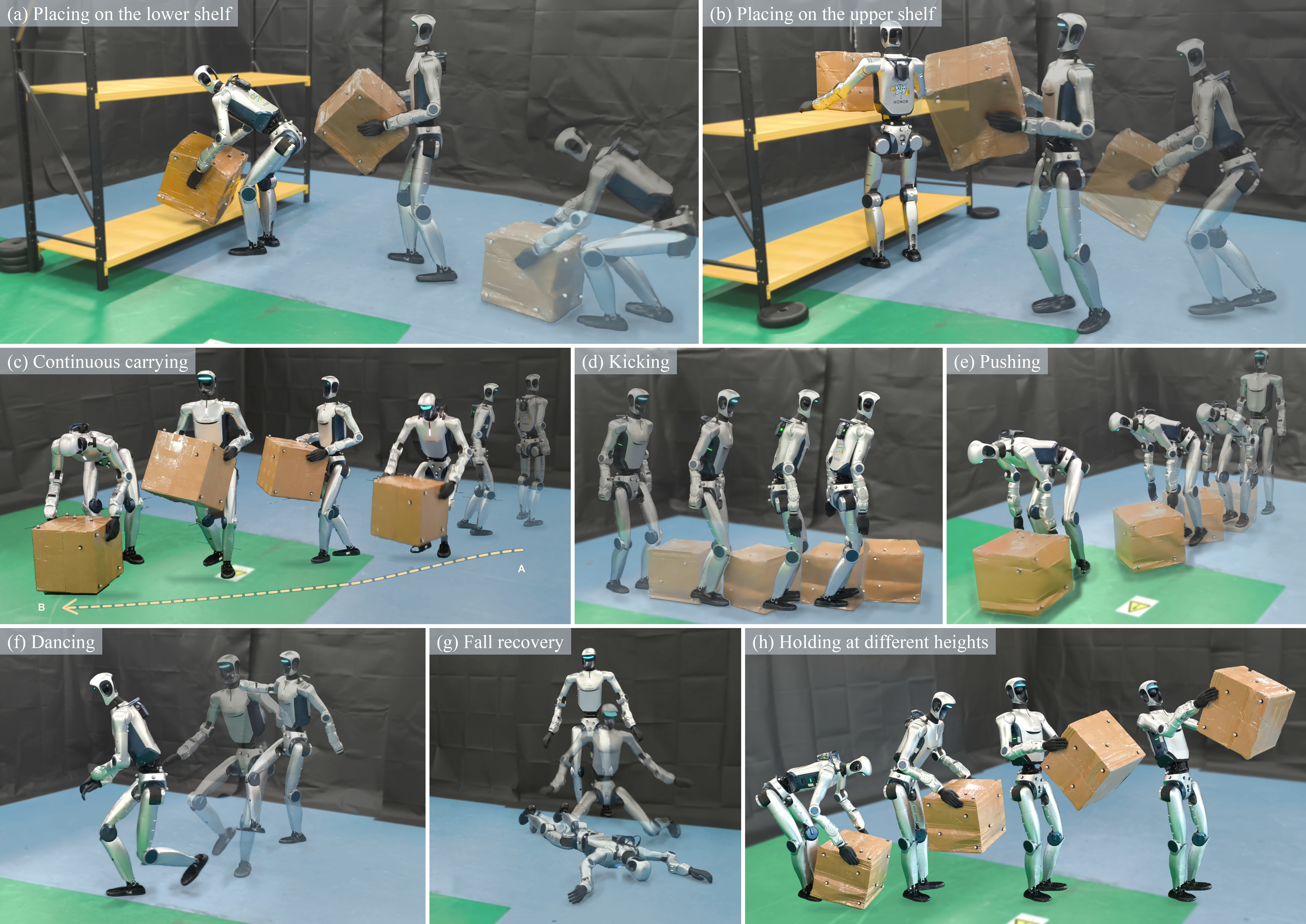}
 \hardwareteasercaption{\textbf{Real-world demonstrations of \method.}
 One frozen policy performs all of these behaviors, selected by latent prompts.
 (a,~b)~Skills that the agent acquired without retraining place a box on the lower and upper levels of a shelf.
 (c) The robot carries a box from A to B, (d) kicks it, and (e) pushes it.
 (f, g) Without an object, the same policy dances and gets up after a fall.
 (h) It holds a box at four heights set by goal prompts.}
 \label{fig:hardware}
 \end{minipage}%
 \vspace{2pt}%
}

\begin{document}
\bstctlcite{IEEEexample:BSTcontrol}
\raggedbottom
\maketitle
\begin{abstract}
Humanoid robots for general-purpose applications must handle interactions beyond their predefined skills, but acquiring new skills should not require retraining the controller.
We present \method, an agentic framework for humanoid loco-manipulation that integrates an interaction behavior foundation model (BFM) with an agent for skill acquisition and reuse.
The BFM exploits forward-backward representations and unsupervised reinforcement learning to embed body and object states in a shared latent space. 
Its policy follows reward, goal, and motion prompts using only proprioception and object pose. 
For multi-stage tasks, the agent combines measured latent behaviors with newly generated reward prompts to build state-feedback programs.
It improves these programs based on trial outcomes and adds them to a persistent skill library when they pass designed completion criteria.
In simulation, \method outperforms four recent interaction controllers on box pickup, carrying, pushing and kicking. 
Across four tasks without predefined callable skills, \method achieves $79.0\%$ held-out success, against $69.9\%$ for staged reward programs.
Real-world demonstrations on a humanoid further show shelf placement with acquired skills, long-horizon box transport, object-free dancing, adaptation to changing goals, and recovery from falls, failed grasps, and human interference.
These results indicate that \method can support the acquisition and reuse of new skills without updating the underlying controller.
\mbox{Project page: \url{https://agenthoi.github.io/}}
\end{abstract}

\section{Introduction}
\label{sec:introduction}

Humanoid robots are expected to perform diverse tasks in human environments, from carrying objects to placing them on shelves. 
These tasks require coordinated whole-body motion, object interaction, and adaptation to changing contacts. 
However, it is difficult to anticipate every interaction during training. 
When a robot meets a task beyond its predefined skills, it should be able to acquire the missing capability without retraining its controller.

Recent studies connect language models to humanoid control through keyframes~\cite{chen2026kino}, contact planning~\cite{taouil2026motiondisco}, and generated policy code~\cite{choi2026hugo}.
These methods enable complex interactions, but often rely on predefined control interfaces or task-specific policies.
Promptable behavior foundation models (BFMs) offer a different way.
Their forward-backward (FB) representations allow a shared policy to follow reward, goal, and motion prompts without task-specific training~\cite{touati2021learning,tirinzoni2025fbcp,li2026bfmzero}.
However, turning such a policy into a reusable skill system remains challenging.
First, these models represent the body only. If the backward map reads only the body state, prompts cannot distinguish object outcomes.
Concurrent object-aware BFMs~\cite{han2026ibfm,lin2026interevolve} tackle this limitation, but their actors rely on explicit object velocities.
Second, a single latent prompt may produce useful motion without completing the task. For example, lowering a box does not guarantee that the robot will release it.
Finally, acquiring a new skill requires more than generating new prompts. Useful behaviors must be combined, tested, and retained for future use.

We present \method, an agentic framework that turns a promptable interaction BFM into an extensible skill library. 
We first develop an interaction BFM that represents body and object states in a shared latent space. 
It learns from both body-motion and interaction data through FB representations and unsupervised reinforcement learning.
The resulting policy supports reward, goal, and motion prompts using only proprioception and object pose history, without explicit object-velocity inputs.
Building on this controller, \method acquires new skills by combining existing latent behaviors with reward prompts generated for missing capabilities.
The agent organizes these behaviors into state-feedback programs, where physical conditions determine when to switch between latent components. 
It then tests the programs, revises them using execution feedback, and registers successful ones only after they meet predefined completion criteria. 
Both the policy and its latent representation remain frozen throughout acquisition. The discovered behaviors can also be reused in later tasks.

We evaluate \method in both simulation and on a real humanoid.
In simulation, \method matches or exceeds four recent interaction controllers on box pickup, carrying, pushing, and kicking. It achieves $90.7\%$ success on kicking compared with $71.7\%$ for I-BFM.
Across four tasks without predefined callable skills, \method achieves $79.0\%$ mean held-out success, compared with $69.9\%$ for staged reward programs and $65.9\%$ for single reward latents.
The discovered latents also improve long-horizon multi-object placement.
In real-world experiments, \method places boxes on the lower and upper levels of a shelf with skills acquired by the agent.
The same controller carries, kicks, and pushes boxes, holds a box at prompted heights, dances without an object, follows moving goals, and recovers from falls, failed grasps, and human interference.
Our contributions are:
\begin{enumerate}
 \item We introduce \method, which turns a promptable BFM into an extensible skill substrate for humanoid-object interaction.
 It acquires new skills at deployment time through reward-grounded latent discovery, program composition, and validated skill registration, without policy updates.
 \item We develop an interaction BFM with designed body-object representations and synchronized observation history. It supports reward, goal, and motion prompts through a shared whole-body policy without explicit object-velocity inputs.
 \item We turn partial latent behaviors into reusable interaction skills through state-feedback program composition and proposal-independent physical validation.
 Validated skills are registered persistently, and the latents discovered along the way are reused in long-horizon tasks.
\end{enumerate}

\section{Related Work}
\label{sec:related}

\subsection{Humanoid-Object Interaction Control}
Physics-based imitation learns coordinated humanoid object behaviors from human demonstrations~\cite{xu2025intermimic,weng2025hdmi}, supported by interaction-preserving retargeting~\cite{yang2025omniretarget}. Real-world systems pair such controllers with scene perception~\cite{wang2025physhsi}.
Generative interaction priors~\cite{xu2026interprior}, distance-field representations~\cite{lin2026lessmimic}, unified tracking and goal following~\cite{he2026ultra}, and contact-flow composition~\cite{yu2026omnicontact} broaden the command interface.
Each controller still exposes a predefined type of command, such as references, goals, or contact states, and a behavior that the command cannot express typically requires new data or training.
In \method, a task instead requests behavior through a latent prompt to one frozen policy.

\subsection{Behavior Foundation Models}
Successor features and FB representations decouple reward specification from predictions of future state occupancy~\cite{barreto2017successor,touati2021learning}.
FB-CPR and BFM-Zero learn promptable humanoid control from action-free motion data with a conditional behavior prior~\cite{tirinzoni2025fbcp,li2026bfmzero}, and UFO provides an extensible training framework~\cite{ufo2026}.
Adversarial skill embeddings and large-scale motion tracking offer other reusable behavior priors~\cite{peng2022ase,luo2025sonic}.
These models represent the body only, so a prompt cannot request an object outcome.
Concurrently with our work, I-BFM extends FB pretraining to humanoid-object interaction by adding object velocity and hand-object contact states, which its actor also observes~\cite{han2026ibfm}.
\method instead defines the backward map and the behavior prior on joint body-object states and restricts the actor to pose observations with a synchronized history.

\begin{figure*}[t]
 \centering
 \includegraphics[width=0.95\textwidth]{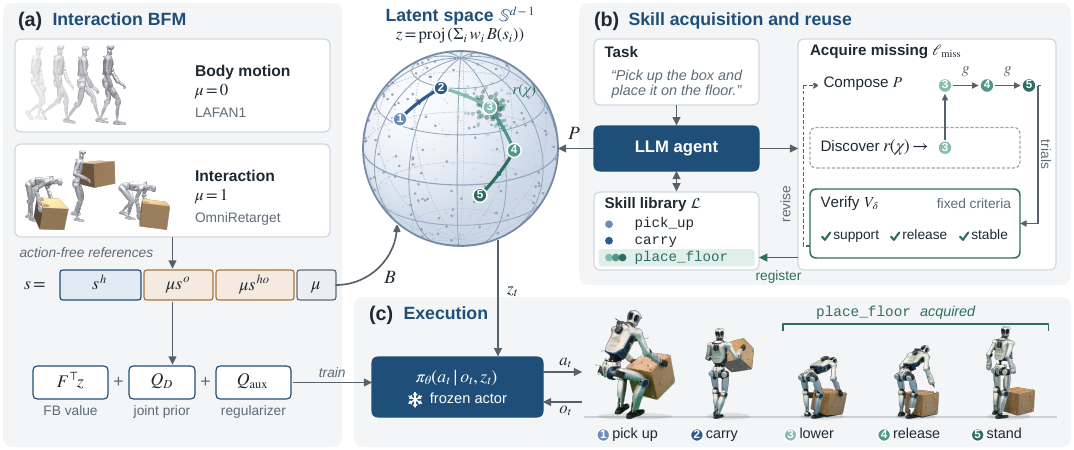}
 \caption{\textbf{AgentHOI overview.}
 (a) The interaction BFM is pretrained on action-free body-motion and interaction references together with online physics transitions.
 The backward map $B$ embeds the interaction state $s$ on the latent sphere $\mathbb{S}^{d-1}$, where every prompt is a weighted embedding $z$. The FB value, a joint body-object prior, and physical regularization train the actor, which is then frozen.
 (b) The agent calls skills from the library $\mathcal L$.
 For a missing skill, it composes latent components into a feedback program $P$ with guards $g$, discovers components through reward prompts for phases that no component performs, and registers the program only if it passes a verifier $V_\delta$.
 (c) Programs select latent prompts $z_t$ along a path on the sphere, and the frozen actor turns them into whole-body actions.}
 \vspace{-0.5cm}
 \label{fig:framework}
\end{figure*}

\subsection{Language-Guided Planning and Skill Acquisition}
Language models ground instructions in skill affordances, generated programs, and spatial value maps~\cite{ahn2022saycan,liang2022code,huang2023voxposer}.
For humanoids, they select keyframes~\cite{chen2026kino}, write policy code over locomotion and end-effector commands~\cite{choi2026hugo}, or propose contact plans that trajectory optimization refines before trackers are trained~\cite{taouil2026motiondisco}.
METATRON lets coding agents write stateful skill programs that prompt a frozen generative policy~\cite{tessler2026metatron}, ASPIRE repairs and validates reusable control programs from execution traces~\cite{lu2026aspire}, and FIBER plans over the latent space of a frozen BFM~\cite{lin2026fiber}.
Closest to our agent, InterEvolve evolves staged reward programs over an object-aware FB controller and retains verified programs for later tasks~\cite{lin2026interevolve}.
\method differs from these agents in what a program is built from and when it becomes a skill.
It composes measured latent components under state-feedback guards, writes rewards only for phases that no component performs, and registers a program only after a verifier fixed before generation accepts it.

\section{Method}
\label{sec:method}

\subsection{Problem Formulation}
\label{sec:formulation}

We model humanoid-object interaction as a partially observable Markov decision process $(\mathcal S,\mathcal O,\mathcal A,\mathcal T,\gamma)$.
The interaction state $s_t$ collects the body state $s^{h}_t$, the object state $s^{o}_t$, and the hand-object geometry $s^{ho}_t$ as
\begin{equation}
 s_t=\big[s^{h}_t,\;\mu_t s^{o}_t,\;\mu_t s^{ho}_t,\;\mu_t\big] .
 \label{eq:state}
\end{equation}

The mask $\mu_t\in\{0,1\}$ indicates whether an object takes part in the behavior.
Actions $a_t$ are joint-position targets tracked by PD controllers.
A single actor $\pi_\theta(a_t\mid o_t,z_t)$ acts on a deployable observation history $o_t$ (\secref{sec:observations}), and the latent prompt $z_t\in\R^{d}$ selects the behavior.

The agent keeps a library $\mathcal L$ of skills and a catalog $\mathcal C$ of components.
A component is a latent with its measured effect, which may cover part of an interaction, such as lowering a held box without releasing it.
A skill completes an interaction as feedback programs.
A program $P$ is a graph whose node $j$ holds a latent $z_j$.
Its edges carry guards $g_{jj'}(\xi_t,n_t)\in\{0,1\}$ on runtime signals $\xi_t$, such as support, contact, and posture measurements, and a number of steps $n_t$ spent in the current node.
With program state $m_t=(j_t,n_t),(z_t,m_{t+1})=P(\xi_t,m_t), a_t\sim\pi_\theta(\cdot\mid o_t,z_t)$,
so a constant latent is a single-node program.
Guards use signals not observed by the actor to encode task arguments. For example, they compare the measured robot and object poses with the goal location to switch among turning, walking, and placing latents.
A task verifier $V_\delta(\tau)\in\{0,1\}$ decides whether a trajectory $\tau$ completes the interaction.
A language model proposes and revises programs between trials, while $P$ and $\pi_\theta$ run the control loop.

\subsection{Interaction Behavior Foundation Model}
\label{sec:foundation}

Acquisition needs a controller that executes every new candidate without retraining.
We build it on forward-backward (FB) representations, extend the represented state from the body to body and object, and regularize behavior with joint body-object demonstrations.

\subsubsection{Forward-Backward Prompts}
\label{sec:fb-preliminaries}

FB learns a family of policies $\pi_z$, implemented by the shared actor, without task rewards~\cite{touati2021learning}.
A forward map $F(s,a,z)$ and a backward map $B(s)$ factorize the discounted successor measure of $\pi_z$ with respect to a state distribution $\rho$,
\begin{equation}
 \begin{aligned}
 &\sum_{k=0}^{\infty}\gamma^k\Pr\!\left(s_{t+k+1}\in\mathrm{d}s'\mid s_t,a_t,\pi_z\right)\\
 &\qquad\approx F(s_t,a_t,z)^\top B(s')\,\rho(\mathrm{d}s'),
 \end{aligned}
 \label{eq:fb}
\end{equation}
so that for a reward $r$, $Q_r^{\pi_z}(s,a)\approx F(s,a,z)^\top z_r$ with $z_r=\E_{s\sim\rho}[B(s)r(s)]$.
Pretraining optimizes each $\pi_z$ for $Q_F(s,a,z)=F(s,a,z)^\top z$, so a new reward selects a policy through its latent alone.
All prompts in \method take one form, a weighted embedding of states,
\begin{equation}
 z=\operatorname{proj}\Big(\sum_{i}w_i\,B(s_i)\Big),\qquad
 \operatorname{proj}(v)=\sqrt{d}\,\frac{v}{\|v\|_2},
 \label{eq:embed}
\end{equation}
and differ only in the states and weights.
Reward prompts weight replay states $s_i\sim\rho$ by $w_i=r_i\exp[\beta(r_i-\max_j r_j)]$ with $r_i=r(s_i)$, which recovers $z_r$ up to scale for $\beta=0$ and concentrates on high-reward states for $\beta>0$.
Goal prompts embed one target state, such as a reference state with the box at a requested height, and motion prompts average a window of $L$ reference states.

\subsubsection{Joint Body-Object Representation}
\label{sec:observations}

A prompt can request an object outcome only if $B$ distinguishes it.
If $B$ read only the body state, two goals that differ only in the object configuration would share one embedding.
Likewise, two rewards with the same expectation given the body state would yield the same prompt.
We therefore define $B$
on the full interaction state of \eqref{eq:state}.
Here $s^{h}$ holds proprioception and full-body kinematics, $s^{o}$ the root-relative object pose and twist, and $s^{ho}$ the two hand-to-object vectors, all in a heading frame that removes root yaw.
The actor instead receives a compact, deployable frame and its history,
\begin{equation}
 \begin{aligned}
 x_t&=\big[s^{p}_t,\;a_{t-1},\;\mu_t y_t,\;\mu_t p^{o}_t,\;\mu_t\big],\\
 o_t&=\big[x_t,x_{t-1},\ldots,x_{t-H}\big].
 \end{aligned}
 \label{eq:actor-obs}
\end{equation}
$s^{p}_t$ is proprioception, $y_t$ holds the positions of the hands, ankles, and torso by forward kinematics from the measured joints. $p^{o}_t$ is the object pose.
With $\mu_t=0$, $x_t$ reduces to proprioception and the previous action, the input of a body-only BFM.
The actor infers object motion and contact from $H$ synchronized past frames, as HAIC infers object velocity from proprioceptive history~\cite{li2026haic}, so it takes no object velocity or contact label as input.
Privileged states enter only $B$, the discriminator, and the critics during training.

\subsubsection{Pretraining}
\label{sec:pretraining}

Body-motion and interaction references share the layout of \eqref{eq:state}.
LAFAN1 clips~\cite{harvey2020lafan} enter with $\mu=0$, which zeroes every object channel, and OmniRetarget clips~\cite{yang2025omniretarget} enter with $\mu=1$ and synchronized robot and object states.
The FB value specifies which outcomes a prompt requests but not how the motion should look.
We therefore adopt FB-CPR~\cite{tirinzoni2025fbcp}, keeping its representation and critic losses, and extend its conditional prior to interaction.
A discriminator $D(s,z)$ separates demonstration state-latent pairs from online pairs, embedding each demonstration window with the motion prompt of \eqref{eq:embed}.
Because it reads the interaction state, it scores body motion together with the object motion it produces.
A critic $Q_D$ predicts the discounted discriminator logit, and an auxiliary critic $Q_{\rm aux}$ predicts the return of auxiliary rewards that penalize torque, action rate, joint limits, undesired contacts, and slippage, following BFM-Zero~\cite{li2026bfmzero}.
The actor maximizes
\begin{equation}
 \begin{aligned}
 J_\pi=\E\big[&Q_F(s,a,z)\\
 &+\eta\big(\lambda_D Q_D(s,a,z)+\lambda_{\rm aux}Q_{\rm aux}(s,a,z)\big)\big],
 \end{aligned}
 \label{eq:actor}
\end{equation}
where $\eta=\operatorname{sg}(\E|Q_F|)$ keeps both regularizers commensurate with the task value.
Training uses action-free references and online physics transitions, without teacher actions or task rewards; afterwards $\pi_\theta$ and $B$ are frozen.

\subsection{Skill Acquisition and Reuse}
\label{sec:agent}
\begin{table*}[!t]
 \centering
 \caption{\textbf{Comparison with interaction controllers.} SR is the success rate (\%) and $E_{\rm obj}$ the final box-to-goal error (cm), as mean $\pm$ SD over three blocks of 100 trials. Best in bold.}
 \label{tab:task_comparison}
 \small
 \setlength{\tabcolsep}{7pt}
 \renewcommand{\arraystretch}{1.15}
 \begin{tabular*}{0.95\textwidth}{@{\extracolsep{\fill}}lccccccc@{}}
 \toprule
 & Pickup Box & \multicolumn{2}{c}{Carry Box} & \multicolumn{2}{c}{Push Box} & \multicolumn{2}{c}{Kick Box}\\
 \cmidrule(lr){2-2}\cmidrule(lr){3-4}\cmidrule(lr){5-6}\cmidrule(lr){7-8}
 Method & SR $\uparrow$ & SR $\uparrow$ & $E_{\rm obj}\downarrow$ & SR $\uparrow$ & $E_{\rm obj}\downarrow$ & SR $\uparrow$ & $E_{\rm obj}\downarrow$\\
 \midrule
 HDMI~\cite{weng2025hdmi} & \msd{84.7}{3.5} & \msd{33.7}{7.1} & \msd{54.8}{3.9} & \msd{25.3}{5.9} & \msd{47.5}{1.3} & \msd{11.0}{2.6} & \msd{66.7}{2.2}\\
 ULTRA~\cite{he2026ultra} & \msd{93.3}{1.2} & \msd{69.7}{1.5} & \msd{31.8}{1.2} & \msd{14.3}{1.5} & \msd{60.7}{2.7} & \msd{3.3}{1.5} & \msd{64.8}{2.4}\\
 OmniContact~\cite{yu2026omnicontact} & \bmsd{100.0}{0.0} & \msd{63.3}{3.1} & \msd{14.7}{0.4} & \msd{95.7}{1.2} & \bmsd{13.2}{1.7} & \msd{5.3}{2.5} & \msd{57.1}{0.4}\\
 I-BFM~\cite{han2026ibfm} & \bmsd{100.0}{0.0} & \msd{88.0}{5.6} & \msd{16.1}{0.5} & \msd{48.7}{2.3} & \msd{22.7}{0.9} & \msd{71.7}{0.6} & \msd{19.6}{0.4}\\
 \midrule
 \textbf{\method (Ours)} & \bmsd{100.0}{0.0} & \bmsd{90.7}{3.2} & \bmsd{12.0}{0.3} & \bmsd{98.3}{1.2} & \bmsd{13.2}{0.5} & \bmsd{90.7}{2.2} & \bmsd{13.7}{0.1}\\
 \bottomrule
 \end{tabular*}
 \vspace{-0.5cm}
\end{table*}

A planner selects skills from $\mathcal L$ and calls them with explicit arguments.
When no skill provides a required outcome, it states the missing outcome as a request $\ell_{\rm miss}$.
Acquisition runs in simulator copies initialized from the current state while the task is paused.
It turns $\ell_{\rm miss}$ into a callable skill by composing components, discovering new ones, and registering only programs that pass the verifier (\algref{alg:acquisition}).

\subsubsection{Composing Feedback Programs}
\label{sec:composition}

Given $\ell_{\rm miss}$, the measured effects of the components in $\mathcal C$, and the reports of earlier trials, the language model proposes programs in a fixed schema.
Each node holds a component or a new reward (\secref{sec:discovery}), and guards test elapsed steps or thresholds on support, clearance, velocity, and posture.
A floor placement, for example, sequences lowering, support transfer, release, and stabilization, and switches nodes when the measured support and posture show that a phase has completed.
When the program switches nodes, the prompt moves to the new latent by spherical interpolation over $T_b$ steps, which smooths the change of intent while the actor keeps responding to its observations.
Each program is tested as a complete interaction, and its trial report records the physical outcome and the criteria that failed.
Low box clearance with the robot still supporting the box, for instance, shows that lowering has not completed release and points the next proposal to that transition.
Failed programs stay in the history, and their useful components remain available for other combinations.

\subsubsection{Reward-Grounded Latent Discovery}
\label{sec:discovery}

When no component performs a phase, or trials have shown a component to be inadequate, a node can instead specify its behavior by a reward $r(\chi)\in[0,1]$.
The reward is written over features $\chi$ exposed by the task adapter, such as clearance, contact, posture, and hand-object geometry.
Each valid reward becomes a latent through the reward prompt of \eqref{eq:embed} on a fixed replay bank $\mathcal B=\{(s_i,\chi_i)\}_{i=1}^{N}$, with $r_i=r(\chi_i)$.
The trials of the program also measure the new latent, and its effect enters $\mathcal C$, so later proposals can reuse it or revise its reward.
One round can therefore compose, discover, and revise at once; a program whose nodes all hold rewards is a staged reward program~\cite{lin2026interevolve}, and one without rewards is a pure composition.

\begin{algorithm}[t]
 \caption{Acquisition of a Callable Interaction Skill}
 \label{alg:acquisition}
 \small
 \begin{algorithmic}[1]
 \Require Request $\ell_{\rm miss}$; frozen $\pi_\theta$, $B$; bank $\mathcal B$;
 catalog $\mathcal C$; library $\mathcal L$; verifier $V_\delta$;
 trial states $\mathcal S_0$; budgets $K,M$
 \Ensure Registered skill, or explicit failure
 \State $\mathcal H\gets\emptyset$ \Comment{proposals and trial reports}
 \For{round $k=1,\ldots,K$}
   \State $\{P_m\}_{m=1}^{M}\gets\operatorname{LLMProgram}(\ell_{\rm miss},\mathcal C,\mathcal H)$
   \Statex \Comment{each node: a component in $\mathcal C$ or a reward $r$}
   \State Replace each checked $r$ by its reward prompt on $\mathcal B$ (\eqref{eq:embed})
   \State Run each $P_m$ from every $s_0\in\mathcal S_0$; score with $V_\delta$
   \State Add new reward latents to $\mathcal C$ with measured effects
   \State Append programs and trial reports to $\mathcal H$
   \If{some $P_m$ passes $V_\delta$ from every $s_0\in\mathcal S_0$}
     \State Register $P_m$ in $\mathcal L$; \Return it
   \EndIf
 \EndFor
 \State \Return failure
 \end{algorithmic}
\end{algorithm}

\subsubsection{Validation and Registration}
\label{sec:validation}

The verifier $V_\delta$ of each task is hand-written and fixed before generation, independent of the proposals: the agent reads which criteria failed but cannot change the success test.
Within $K$ rounds of at most $M$ proposals, a program is registered only if it passes $V_\delta$ from every development state in $\mathcal S_0$.
For floor placement, $V_\delta$ requires that the box be lifted and carried, and that over the final second it rest on the floor within 20\,cm of the goal, still and free of arm contact, with the robot upright.
A registered skill is stored with its program, the planner replans with it, and later requests call it without reward or program synthesis.

\section{Experiments}
\label{sec:experiments}

We evaluate \method to answer four questions:
(i) how the frozen controller compares with recent interaction controllers (\secref{sec:task-performance});
(ii) whether the agent acquires skills missing from its library and reuses what it discovers (\secref{sec:acquisition_eval});
(iii) which parts of the agent and of the joint body-object foundation matter (\secref{sec:ablations}); and
(iv) whether the controller carries over to a real humanoid (\secref{sec:hardware}).

\subsection{Experimental Setup}
\label{sec:setup}

\paragraph{Controller}
We train the controller in simulation for the 29-joint humanoid robot at 50\,Hz, sampling LAFAN1 and OmniRetarget clips with probabilities $0.3$ and $0.7$.
The actor reads $H=4$ past frames, and domain randomization covers box mass and friction, PD gains, control delay, joint torques, and sensor noise.

\paragraph{Tasks and metrics}
Pickup lifts a box from the floor and holds it. Carry Box carries it at least 0.5\,m and places it on the floor at a goal. Push and Kick move it to a goal with the hands and the legs.
Pickup succeeds when the box rises at least 30\,cm and stays held for 1\,s.
The other tasks succeed when the box ends within 20\,cm of the goal with the robot upright, and for Carry Box also released at rest.
We report the success rate (SR) and the final box-to-goal error $E_{\rm obj}$ over all trials, in three blocks of 100 randomized trials.

\paragraph{Baselines}
We compare with HDMI~\cite{weng2025hdmi}, which tracks interaction motions learned from human videos; ULTRA~\cite{he2026ultra}, which unifies dense tracking and sparse goal following; OmniContact~\cite{yu2026omnicontact}, which chains meta-skills through contact flow; and the concurrent I-BFM~\cite{han2026ibfm}.
As in I-BFM~\cite{han2026ibfm}, \method executes each task with existing catalog latents chained by a fixed state machine, using a reward prompt for Push and a motion prompt for Kick.

\subsection{Comparison with Interaction Controllers}
\label{sec:task-performance}

As shown in \tabref{tab:task_comparison}, \method succeeds in every Pickup trial and in $98.3\%$ of Push and $90.7\%$ of Kick trials, and completes $90.7\%$ of Carry Box trials with the lowest endpoint error, $12.0$\,cm.
Kick separates the methods most. The tracking controllers HDMI and ULTRA reach at most $11.0\%$, and I-BFM reaches $71.7\%$.
OmniContact comes close on Push ($95.7\%$) but not on Kick ($5.3\%$), whereas our \method handles both tasks well.

\paragraph{One component in isolation}
A single latent produces state-dependent behavior, but only within a bounded region.
Run alone as a constant prompt from a standing start, the lift latent of the supplied pickup skill turns, approaches, and lifts a box placed anywhere within 1.2\,m, but holds a table in only $42\%$ of trials and never lifts a chair.
These limits are what the catalog records about a component, and they are why \method composes components with navigation and guards and acquires new ones where none suffices, as for lifting the table.

\begin{figure*}[t]
 \centering
 \includegraphics[width=0.99\textwidth]{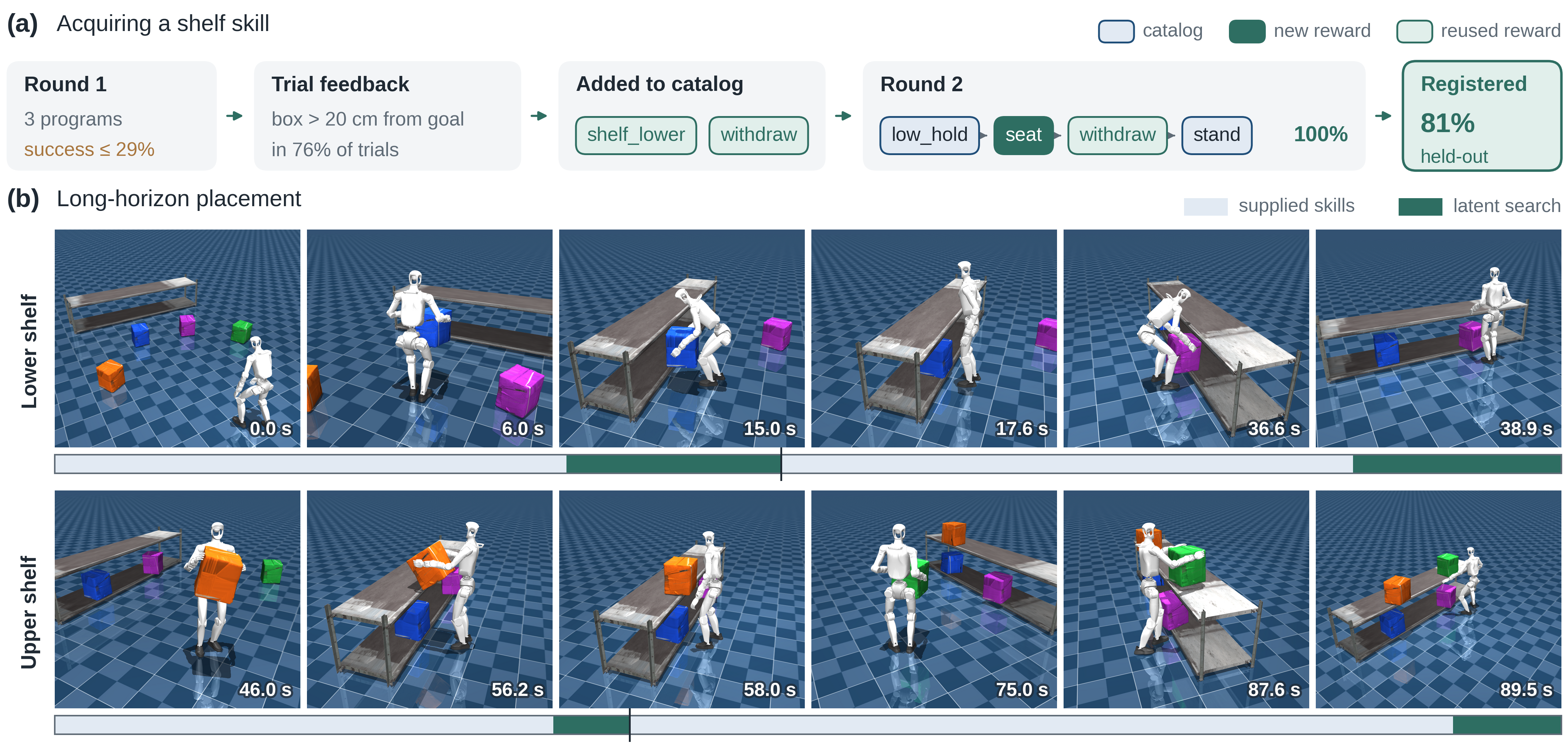}
 \caption{\textbf{Skill acquisition and long-horizon placement.}
 (a) One Shelf-30 run: the two rewards written in round 1 are measured in its trials and enter the catalog, and the round-2 program that reuses one of them is registered. Round percentages are development success; 81\% is held-out success.
 (b) Four boxes onto a two-level rack in one continuous episode: two on the lower board (top row), then two on the upper board (bottom row). Approach, pickup, and carry are supplied skills; placement and release are chosen by a rolling latent search.}
 \label{fig:acquire}
\end{figure*}

\begin{table*}[!t]
 \centering
 \caption{\textbf{Skill acquisition from the base catalog.} SR is the held-out success rate (\%) of the returned program, as mean $\pm$ SD over three runs; Reg.\ counts runs that registered a program, and Calls and Rollouts are per run. Best in bold. $^\dagger$State machine of \tabref{tab:task_comparison} as a program for Floor; nearest existing skill otherwise.}
 \label{tab:acquisition}
 \small
 \setlength{\tabcolsep}{3pt}
 \renewcommand{\arraystretch}{1.15}
 \begin{tabular*}{0.95\textwidth}{@{\extracolsep{\fill}}lccccccc@{}}
 \toprule
 Method & Floor $\uparrow$ & Shelf-30 $\uparrow$ & Shelf-50 $\uparrow$ & Lift-table $\uparrow$ & Reg.\ $\uparrow$ & Calls $\downarrow$ & Rollouts $\downarrow$\\
 \midrule
 Reference program$^\dagger$ & 84.0 & 0.0 & 0.0 & 34.0 & -- & -- & --\\
 Single reward latent & \msd{86.0}{4.0} & \msd{76.3}{13.6} & \msd{63.9}{5.2} & \msd{37.3}{6.7} & 8/12 & 3.8 & 85\\
 Staged reward program~\cite{lin2026interevolve} & \msd{82.0}{9.5} & \msd{72.9}{6.3} & \msd{73.5}{2.4} & \msd{51.3}{15.0} & 8/12 & 3.6 & 82\\
 \midrule
 \textbf{\method (Ours)} & \bmsd{90.0}{2.6} & \bmsd{77.0}{4.2} & \bmsd{90.7}{8.4} & \bmsd{58.3}{12.6} & \textbf{9/12} & \textbf{3.3} & \textbf{74}\\
 \bottomrule
 \end{tabular*}
 \vspace{-0.5cm}
\end{table*}

\subsection{Skill Acquisition and Reuse}
\label{sec:acquisition_eval}

\paragraph{Tasks}
Whereas \tabref{tab:task_comparison} evaluates the frozen controller using predefined task programs, here we evaluate the agent's ability to acquire skills from a deliberately restricted initial library.
We provide only approach, pickup, and carry skills, and ask the agent to acquire four missing skills.
For Floor, we retain the latent components used by the Carry Box state machine in \tabref{tab:task_comparison}, but withhold the complete program from the agent's skill library.
The same state machine is evaluated separately as the Reference program baseline in \tabref{tab:acquisition}.
Shelf-30 and Shelf-50 place the box on a 30 or 50\,cm shelf board under the same criterion, with the board as support.
Lift-table picks up an unseen 1\,kg table after a supplied approach and must hold it upright at the end of a 20\,s trial.
Reuse is evaluated on Rack-4, which places four boxes on both boards of a two-level rack in one episode (\figref{fig:acquire}(b)), on ten layouts without restarts.

\paragraph{Protocol}
All methods share the frozen controller, catalog, supplied skills, language model (\texttt{gpt-6-astra}), and verifier.
Each run allows up to five rounds of at most three proposals on a fixed set of development states.
It returns the registered program, or otherwise the best candidate, which $V_\delta$ scores on separate held-out states, and each setup runs three times.
Held-out success is evaluated for the returned program, including the best candidate when registration fails.
Registration rate is reported separately.

\paragraph{Baselines}
Single reward latent executes one language-model reward as a constant latent, the reward interface of FB controllers~\cite{han2026ibfm}.
Staged reward program chains up to four rewards by signal guards, as in InterEvolve~\cite{lin2026interevolve}, and equals \method without catalog components.
Both revise their rewards from the same trial reports and budget.

\paragraph{Acquisition}
\method attains the highest mean held-out success on every task, $79.0\%$ on average against $69.9\%$ for staged reward programs and $65.9\%$ for single reward latents (\tabref{tab:acquisition}).
It also uses the fewest language-model calls and rollouts on average.
A single reward suffices for Floor and Shelf-30, but Shelf-50 and Lift-table need several stages.
Staging raises them from $63.9\%$ to $73.5\%$ and from $37.3\%$ to $51.3\%$, and composing measured components with discovered rewards raises them further, to $90.7\%$ and $58.3\%$.
Almost all programs of \method contain a discovered latent, and more than half reuse one written in an earlier round.
In the Shelf-30 run of \figref{fig:acquire}(a), the first-round programs leave the box more than 20\,cm from the goal in most development trials.
Their two rewards, lowering to shelf height and withdrawing the hands, enter the catalog.
The round-2 program combines the withdrawing reward with catalog components and a new seating reward, and reaches $81\%$ held-out success.

\begin{figure}[!t]
 \centering
 \includegraphics[width=\columnwidth]{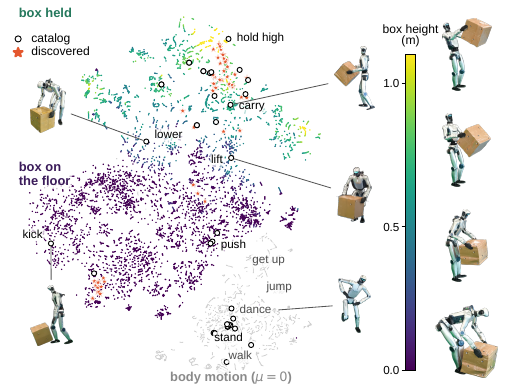}
 \caption{\textbf{Latent space of the interaction BFM.} t-SNE of the backward embeddings $B(s)$ of interaction states, coloured by box height, and of body motions (grey). Circles mark catalog components and stars latents discovered by \method; real-robot frames show the behaviors at marked latents.}
 \label{fig:latent}
\end{figure}

\begin{figure*}[t]
 \centering
 \includegraphics[width=0.99\textwidth]{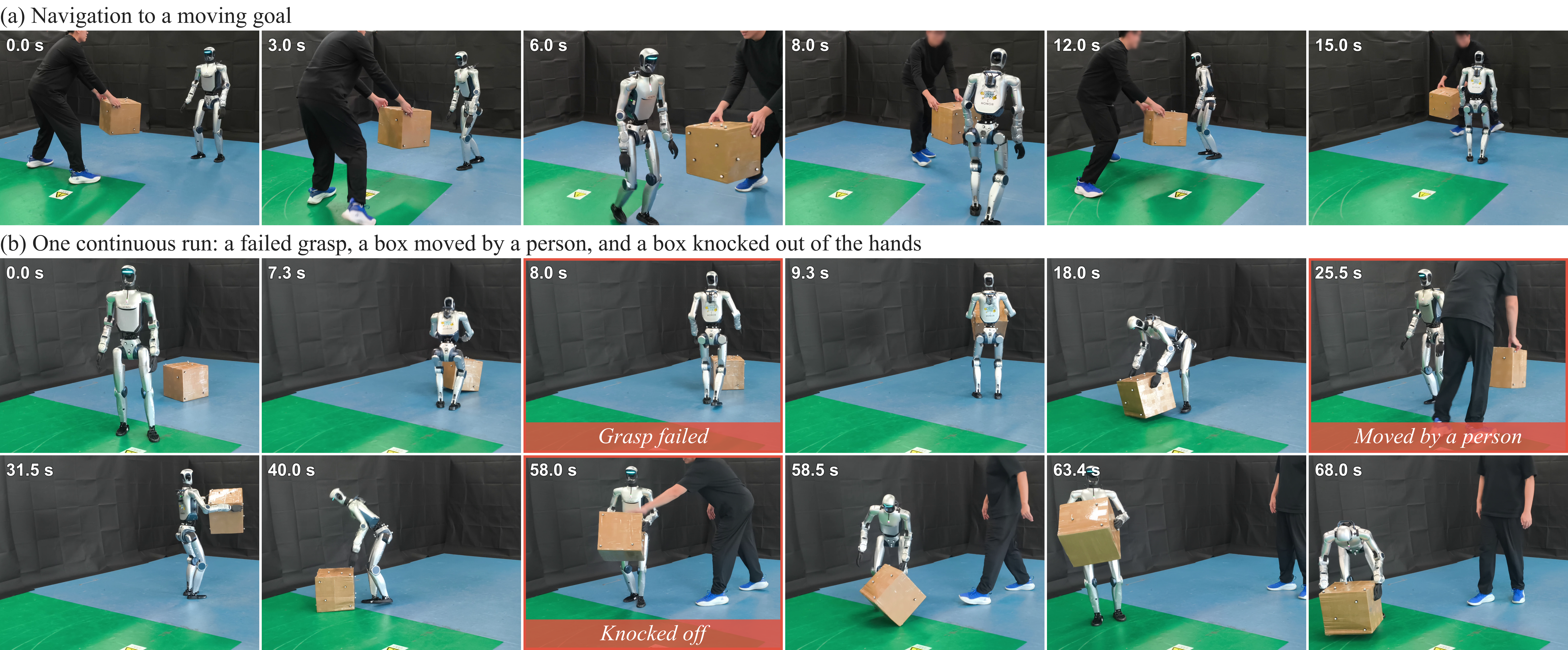}
 \caption{\textbf{Closed-loop behavior on real humanoid robots.}
 (a) Navigation with online goal updates: the goal is the position of a hand-carried box, and the robot redirects toward each new goal as soon as it is updated.
 (b) One continuous run. The robot fails its first grasp, grasps again, and places the box at the goal.
 A person moves the box away, and the robot picks it up and returns it.
 A person then knocks the box out of its hands, and the robot picks it up and places it.
 Red frames mark the failed grasp and the two interventions.}
 \vspace{-0.5cm}
 \label{fig:closedloop}
\end{figure*}

\paragraph{Acquisition over rounds}
Held-out success of the returned program rises from $52.9\%$ after round 1 to $79.0\%$ after round 5 (\tabref{tab:reuse}(a)).
The largest gain, $18.6$ points, comes in round 2, the first whose proposals see failure reports of earlier candidates.
A run stops once a program registers, averaging $3.3$ language-model calls and $74$ rollouts.

\paragraph{Reuse in long-horizon placement}
Discovered latents are also reused without further acquisition.
On Rack-4, after the supplied skills carry a box to the rack, a rolling search re-selects the latent every 0.2\,s.
It previews 256 candidates, catalog latents and their blends, for 0.8\,s in simulator copies, and scores them on insertion depth, board clearance, box tilt, and hand contact.
In the episode of \figref{fig:acquire}(b), discovered latents fill $74\%$ of the search time.
Adding all discovered latents raises the boxes placed from $60.0\%$ to $85.0\%$ and the completed episodes from $10\%$ to $50\%$, and shortens the time to release from $9.4$ to $6.4$\,s (\tabref{tab:reuse}(b)).

\begin{table}[t]
 \centering
 \caption{\textbf{Acquisition over rounds and reuse.} (a) Held-out SR (\%) after each round, with cumulative calls and rollouts per run. (b) Rack-4: boxes placed (SR) and episodes completed (\%), with search plans and seconds to release per placed box. Best in bold.}
 \label{tab:reuse}
 \small
 \setlength{\tabcolsep}{2pt}
 \renewcommand{\arraystretch}{1.15}
 \begin{tabular*}{0.95\columnwidth}{@{\extracolsep{\fill}}lccc@{}}
 \multicolumn{4}{@{}l}{(a) Acquisition over rounds}\\
 \toprule
 Round & SR $\uparrow$ & Calls & Rollouts\\
 \midrule
 1 & 52.9 & 1.0 & 23\\
 2 & 71.5 & 1.8 & 42\\
 3 & 73.6 & 2.5 & 57\\
 4 & 74.0 & 2.9 & 67\\
 5 (final) & \textbf{79.0} & 3.3 & 74\\
 \bottomrule
 \end{tabular*}
 \vspace{-0.2cm}

 \vspace{6pt}
 \begin{tabular*}{0.95\columnwidth}{@{\extracolsep{\fill}}lcccc@{}}
 \multicolumn{5}{@{}l}{(b) Reuse in Rack-4}\\
 \toprule
 Catalog & SR $\uparrow$ & Episodes $\uparrow$ & Plans $\downarrow$ & Time $\downarrow$\\
 \midrule
 base & 60.0 & 10 & 48.0 & 9.4\\
 + Shelf, Floor latents & 62.5 & 20 & 34.1 & 6.7\\
 + all discovered & \textbf{85.0} & \textbf{50} & \textbf{32.8} & \textbf{6.4}\\
 \bottomrule
 \end{tabular*}
 \vspace{-0.3cm}
\end{table}

\subsection{Ablations}
\label{sec:ablations}

\paragraph{Agent}
Each agent ablation removes one part of \method under the acquisition protocol of \secref{sec:acquisition_eval}, and every one lowers success on Lift-table (\tabref{tab:agent_ablation}).
Without latent discovery, the agent only composes existing components, and Shelf-50 drops from $90.7\%$ to $71.0\%$, whereas Floor and Shelf-30 change little.
Without failure feedback, the agent sees only pass counts, not which criterion failed: Floor and Shelf-30 fall to $57.7\%$ and $53.3\%$, and few runs register.
Without state guards, nodes switch on elapsed time, which suffices for Floor and Shelf-30 but not for the multi-stage Shelf-50 ($13.3\%$).
Without the fixed verifier, the language model writes its own success check, which decides registration while $V_\delta$ still scores held-out states; Shelf-30, Shelf-50, and Lift-table drop by 5 to 13 points.

\paragraph{Physical foundation}
\tabref{tab:foundation_ablation} ablates the joint representation and the actor history; each variant changes one network's input and is retrained with the same data, budget, and prompts.
A body-only $B$ embeds only the body state $s^{h}$ of \eqref{eq:state} in each prompt: Pickup stays at $99.7\%$, but Carry falls to $61.3\%$ and Kick, where the box leaves the body, to $0.3\%$.
A body-only discriminator cannot tell whether the box follows the body, and every task falls below $6\%$.
An actor that reads only the current frame $x_t$ of \eqref{eq:actor-obs} lowers Carry and Kick from $90.7\%$ to $9.7\%$ and $16.7\%$.
Dropping only the past object poses lowers them to $15.3\%$ and $37.3\%$, consistent with the policy inferring object motion and contact from its history.
\figref{fig:latent} shows the latent space of the frozen backward map.
Body-only motions form their own region, grouped into walking, dancing, jumping, and getting up.
Interaction states are ordered by box height from the floor to above the head, so one embedding encodes the joint body-object state.

\begin{table}[t]
 \centering
 \caption{\textbf{Ablations of the agent.} Held-out SR (\%) as mean $\pm$ SD over three runs, and runs that registered a program, as in \tabref{tab:acquisition}. Best in bold.}
 \label{tab:agent_ablation}
 \small
 \setlength{\tabcolsep}{1pt}
 \renewcommand{\arraystretch}{1.15}
 \begin{tabular*}{\columnwidth}{@{\extracolsep{\fill}}lccccc@{}}
 \toprule
 Variant & Floor\,$\uparrow$ & Shelf-30\,$\uparrow$ & Shelf-50\,$\uparrow$ & Lift-table\,$\uparrow$ & Reg.\,$\uparrow$\\
 \midrule
 w/o discovery & \msd{89.7}{6.1} & \msd{75.3}{2.1} & \msd{71.0}{7.8} & \msd{38.3}{1.2} & 7/12\\
 w/o feedback & \msd{57.7}{14.6} & \msd{53.3}{5.2} & \msd{61.8}{4.6} & \msd{40.3}{4.2} & 3/12\\
 w/o state guards & \bmsd{90.0}{3.6} & \msd{74.2}{3.7} & \msd{13.3}{3.2} & \msd{41.7}{5.5} & 6/12\\
 w/o verifier & \msd{88.0}{5.3} & \msd{68.4}{8.3} & \msd{86.0}{11.4} & \msd{45.3}{19.6} & 9/12\\
 \midrule
 \textbf{\method} & \bmsd{90.0}{2.6} & \bmsd{77.0}{4.2} & \bmsd{90.7}{8.4} & \bmsd{58.3}{12.6} & \textbf{9/12}\\
 \bottomrule
 \end{tabular*}
 \vspace{-0.1cm}
\end{table}

\begin{table}[t]
 \centering
 \caption{\textbf{Ablations of the interaction BFM.} SR (\%) on the tasks of \tabref{tab:task_comparison}, as mean $\pm$ SD. Best in bold.}
 \label{tab:foundation_ablation}
 \small
 \setlength{\tabcolsep}{2pt}
 \renewcommand{\arraystretch}{1.15}
 \begin{tabular*}{\columnwidth}{@{\extracolsep{\fill}}lcccc@{}}
 \toprule
 Variant & Pickup $\uparrow$ & Carry $\uparrow$ & Push $\uparrow$ & Kick $\uparrow$\\
 \midrule
 body-only $D$ & \msd{0.0}{0.0} & \msd{0.0}{0.0} & \msd{2.7}{2.1} & \msd{5.7}{1.5}\\
 body-only $B$ & \msd{99.7}{0.6} & \msd{61.3}{1.5} & \msd{83.0}{1.0} & \msd{0.3}{0.6} \\
 w/o synchronized history & \msd{79.7}{0.6} & \msd{9.7}{1.2} & \msd{62.3}{6.8} & \msd{16.7}{1.5}\\
 w/o object-pose history & \msd{84.3}{3.1} & \msd{15.3}{1.2} & \msd{81.7}{3.2} & \msd{37.3}{8.3}\\
 \midrule
 \textbf{\method} & \bmsd{100.0}{0.0} & \bmsd{90.7}{3.2} & \bmsd{98.3}{1.2} & \bmsd{90.7}{2.2}\\
 \bottomrule
 \end{tabular*}
 \vspace{-0.2cm}
\end{table}

\subsection{Hardware Demonstrations}
\label{sec:hardware}

On hardware, a 200\,Hz motion-capture system measures the poses of the box and the robot pelvis.
In \figref{fig:hardware}(a, b), programs registered by the agent place a box on both levels of a shelf.
The other panels run catalog latents chained by a state machine, as in \tabref{tab:task_comparison}: the robot carries, kicks, and pushes boxes, dances without an object, recovers from a fall, and holds a box at four heights set by goal prompts.
\figref{fig:closedloop} shows closed-loop behavior under human interference.
The robot navigates to a goal that is updated online, and within one run it grasps again after a failed grasp, returns a box that a person moved, and recovers a box knocked out of hands.

\section{Conclusion}

We presented \method, an agentic framework that turns a frozen interaction BFM into an extensible library of humanoid-object interaction skills.
Its interaction BFM embeds body and object states in one latent space, so that reward, goal, and motion prompts request object outcomes from a single whole-body policy that acts from deployable observations.
On top of it, an agent composes measured latent components and newly discovered reward latents into feedback programs, and registers only those that pass criteria fixed before generation, acquiring new skills without policy updates.
In simulation, the frozen controller matches or exceeds recent interaction controllers, and the agent attains the highest success among the compared acquisition methods on skills missing from its library.
The latents it discovers are reused in long-horizon placement.
In real-world experiments, acquired skills place boxes on a shelf, and the same controller transports boxes, dances, follows moving goals, and recovers from falls and human interference.
We hope this work brings us closer to general-purpose humanoids that can continually acquire and reuse interaction skills.

\bibliographystyle{IEEEtran}
\bibliography{agenthoi}

\begin{thebibliography}{10}
\providecommand{\url}[1]{#1}
\csname url@samestyle\endcsname
\providecommand{\newblock}{\relax}
\providecommand{\bibinfo}[2]{#2}
\providecommand{\BIBentrySTDinterwordspacing}{\spaceskip=0pt\relax}
\providecommand{\BIBentryALTinterwordstretchfactor}{4}
\providecommand{\BIBentryALTinterwordspacing}{\spaceskip=\fontdimen2\font plus
\BIBentryALTinterwordstretchfactor\fontdimen3\font minus
  \fontdimen4\font\relax}
\providecommand{\BIBforeignlanguage}[2]{{%
\expandafter\ifx\csname l@#1\endcsname\relax
\typeout{** WARNING: IEEEtran.bst: No hyphenation pattern has been}%
\typeout{** loaded for the language `#1'. Using the pattern for}%
\typeout{** the default language instead.}%
\else
\language=\csname l@#1\endcsname
\fi
#2}}
\providecommand{\BIBdecl}{\relax}
\BIBdecl

\bibitem{chen2026kino}
S.~Chen \emph{et~al.}, ``{KINO}: A keyframe interface for {VLM} planning and
  whole-body control in humanoid loco-manipulation,'' arXiv preprint
  arXiv:2609.18869, 2026.

\bibitem{taouil2026motiondisco}
I.~Taouil \emph{et~al.}, ``{MotionDisco}: Motion discovery for extreme humanoid
  loco-manipulation,'' arXiv preprint arXiv:2606.06139, 2026.

\bibitem{choi2026hugo}
S.~Choi \emph{et~al.}, ``{HuGo}: {LLMs} as whole-body policy code designers for
  humanoid loco-manipulation,'' arXiv preprint arXiv:2609.30594, 2026.

\bibitem{touati2021learning}
A.~Touati \emph{et~al.}, ``Learning one representation to optimize all
  rewards,'' in \emph{Proc. Adv. Neural Inf. Process. Syst. (NeurIPS)}, 2021.

\bibitem{tirinzoni2025fbcp}
A.~Tirinzoni \emph{et~al.}, ``Zero-shot whole-body humanoid control via
  behavioral foundation models,'' in \emph{Proc. Int. Conf. Learn. Represent.
  (ICLR)}, 2025.

\bibitem{li2026bfmzero}
Y.~Li \emph{et~al.}, ``{BFM-Zero}: A promptable behavioral foundation model for
  humanoid control using unsupervised reinforcement learning,'' in \emph{Proc.
  Int. Conf. Learn. Represent. (ICLR)}, 2026.

\bibitem{han2026ibfm}
Z.~Han \emph{et~al.}, ``{I-BFM}: Reward-conditioned robust humanoid interaction
  via unsupervised reinforcement learning,'' arXiv preprint arXiv:2610.06129,
  2026.

\bibitem{lin2026interevolve}
Z.~Lin \emph{et~al.}, ``{InterEvolve}: Test-time evolution of reward programs
  for humanoid loco-manipulation,'' arXiv preprint arXiv:2610.02196, 2026.

\bibitem{xu2025intermimic}
S.~Xu \emph{et~al.}, ``{InterMimic}: Towards universal whole-body control for
  physics-based human-object interactions,'' in \emph{Proc. IEEE/CVF Conf.
  Comput. Vis. Pattern Recognit. (CVPR)}, 2025.

\bibitem{weng2025hdmi}
H.~Weng \emph{et~al.}, ``{HDMI}: Learning interactive humanoid whole-body
  control from human videos,'' arXiv preprint arXiv:2509.16757, 2025.

\bibitem{yang2025omniretarget}
L.~Yang \emph{et~al.}, ``{OmniRetarget}: Interaction-preserving data generation
  for humanoid whole-body loco-manipulation and scene interaction,'' in
  \emph{Proc. IEEE Int. Conf. Robot. Autom. (ICRA)}, 2026.

\bibitem{wang2025physhsi}
H.~Wang \emph{et~al.}, ``{PhysHSI}: Towards a real-world generalizable and
  natural humanoid-scene interaction system,'' in \emph{Proc. IEEE Int. Conf.
  Robot. Autom. (ICRA)}, 2026.

\bibitem{xu2026interprior}
S.~Xu \emph{et~al.}, ``{InterPrior}: Scaling generative control for
  physics-based human-object interactions,'' in \emph{Proc. IEEE/CVF Conf.
  Comput. Vis. Pattern Recognit. (CVPR)}, 2026.

\bibitem{lin2026lessmimic}
Y.~Lin \emph{et~al.}, ``{LessMimic}: Versatile humanoid-object interaction with
  unified distance field representations,'' arXiv preprint arXiv:2602.21723,
  2026.

\bibitem{he2026ultra}
X.~He \emph{et~al.}, ``{ULTRA}: Unified multimodal control for autonomous
  humanoid whole-body loco-manipulation,'' in \emph{Proc. IEEE/RSJ Int. Conf.
  Intell. Robots Syst. (IROS)}, 2026.

\bibitem{yu2026omnicontact}
R.~Yu \emph{et~al.}, ``{OmniContact}: Chaining meta-skills via contact flow for
  generalizable humanoid loco-manipulation,'' in \emph{Proc. Conf. Robot Learn.
  (CoRL)}, 2026.

\bibitem{barreto2017successor}
A.~Barreto \emph{et~al.}, ``Successor features for transfer in reinforcement
  learning,'' in \emph{Proc. Adv. Neural Inf. Process. Syst. (NeurIPS)}, 2017.

\bibitem{ufo2026}
\BIBentryALTinterwordspacing
{RoboParty Lab Team}, ``{UFO}: An unsupervised reinforcement learning framework
  for humanoid control,'' GitHub repository, 2026. [Online]. Available:
  \url{https://github.com/Roboparty/UFO}
\BIBentrySTDinterwordspacing

\bibitem{peng2022ase}
X.~B. Peng \emph{et~al.}, ``{ASE}: Large-scale reusable adversarial skill
  embeddings for physically simulated characters,'' \emph{ACM Trans. Graph.},
  vol.~41, no.~4, 2022.

\bibitem{luo2025sonic}
Z.~Luo \emph{et~al.}, ``{SONIC}: Supersizing motion tracking for natural
  humanoid whole-body control,'' \emph{Sci. Robot.}, vol.~11, no. 117, 2026,
  {Art. no.} eaed4592.

\bibitem{ahn2022saycan}
M.~Ahn \emph{et~al.}, ``Do as {I} can, not as {I} say: Grounding language in
  robotic affordances,'' in \emph{Proc. Conf. Robot Learn. (CoRL)}, 2022.

\bibitem{liang2022code}
J.~Liang \emph{et~al.}, ``Code as policies: Language model programs for
  embodied control,'' in \emph{Proc. IEEE Int. Conf. Robot. Autom. (ICRA)},
  2023.

\bibitem{huang2023voxposer}
W.~Huang \emph{et~al.}, ``{VoxPoser}: Composable {3D} value maps for robotic
  manipulation with language models,'' in \emph{Proc. Conf. Robot Learn.
  (CoRL)}, 2023.

\bibitem{tessler2026metatron}
C.~Tessler \emph{et~al.}, ``{METATRON}: A promptable whole-body execution layer
  for humanoids,'' arXiv preprint arXiv:2610.38027, 2026.

\bibitem{lu2026aspire}
R.~Lu \emph{et~al.}, ``{ASPIRE}: Agentic /{Skills} discovery for robotics,''
  arXiv preprint arXiv:2607.00272, 2026.

\bibitem{lin2026fiber}
Y.~Lin \emph{et~al.}, ``Action-aligned latent planning for versatile humanoid
  loco-manipulation,'' arXiv preprint arXiv:2610.24675, 2026.

\bibitem{li2026haic}
D.~Li \emph{et~al.}, ``{HAIC}: Humanoid agile object interaction control via
  dynamics-aware world model,'' in \emph{Proc. Robot.: Sci. Syst. (RSS)}, 2026.

\bibitem{harvey2020lafan}
F.~G. Harvey \emph{et~al.}, ``Robust motion in-betweening,'' \emph{ACM Trans.
  Graph.}, vol.~39, no.~4, 2020.

\end{thebibliography}
\end{document}